\documentclass[letterpaper]{article} %
\usepackage[preprint]{aaai2027}  %
\usepackage[hyphens]{url}  %
\usepackage{graphicx} %
\usepackage{natbib}  %
\usepackage{caption} %
\usepackage{booktabs}
\usepackage{amsfonts}
\usepackage{amsmath}
\usepackage{amssymb}
\usepackage{xcolor}
\usepackage{multirow}
\usepackage{xspace}
\usepackage{enumitem}
\usepackage{pifont}
\usepackage{colortbl}
\usepackage{tabularx}

\usepackage{algorithm}
\usepackage{algorithmic}
\usepackage{fancyvrb}
\usepackage{fvextra}
\usepackage{textcomp}
\DeclareTextSymbol{\textasciigrave}{T1}{0}
\DeclareUnicodeCharacter{2713}{\checkmark}
\DeclareUnicodeCharacter{2192}{\ensuremath{\rightarrow}}
\DeclareUnicodeCharacter{2014}{--}
\DefineVerbatimEnvironment{PromptBlock}{Verbatim}{
fontsize=\tiny,
breaklines=true,
breakbefore={<},
breakafter={>(},
breakautoindent=false,
breakindent=0pt
}

\title{Recoverable Context Compression for Long-Horizon LLM Agents}

\def\ie{\emph{i.e.}}
\def\eg{\emph{e.g.}}
\def\etal{\emph{et al.}}
\def\wrt{\emph{w.r.t.}}

\author{
    Sungyeon Kim\equalcontrib,
    Kevin Cheang\equalcontrib,
    Murali Krishna Ramanathan,
    Anoop Deoras
}
\affiliations{
    Amazon\\
    Santa Clara, CA, USA\\
    \{sunykim, kcheang, mkraman, adeoras\}@amazon.com
}

\begin{document}

\maketitle

\definecolor{cbblue}{rgb}{0.21,0.49,0.74}
\definecolor{cbgreen}{rgb}{0.22,0.71,0.29}
\definecolor{cborange}{rgb}{0.99,0.56,0.38}
\definecolor{cbred}{rgb}{0.78,0.16,0.04}
\definecolor{cbgray}{gray}{0.55}

\newcommand{\cmark}{\textcolor{cbgreen}{\ding{51}}}
\newcommand{\xmark}{\textcolor{cbred}{\ding{55}}}

\newcommand{\cb}{\textsc{Context Bookmarking}\xspace}
\newcommand{\cbv}{\textsc{CB}\xspace}

\newcommand{\runin}[1]{\smallskip\noindent\textbf{#1}}

\newcommand{\Fig}[1]{Fig.~\ref{fig:#1}}
\newcommand{\Sec}[1]{Sec.~\ref{sec:#1}}
\newcommand{\Eq}[1]{Eq.~(\ref{eq:#1})}
\newcommand{\Tbl}[1]{Table~\ref{tab:#1}}

\def\ie{\emph{i.e.}}
\def\eg{\emph{e.g.}}
\def\etal{\emph{et~al.}}
\def\wrt{\emph{w.r.t.}}

\newcommand{\rng}[2]{{\scriptsize\mbox{#1--#2}}}
 
\begin{abstract}
Long-horizon LLM agents accumulate message histories that repeatedly exceed context windows. 
Compression-based methods manage this growth by shrinking the working context. These methods 
are fast and low-overhead, but the original messages are permanently lost. Memory-augmented methods
retain past messages in an external store and retrieve them through approximate search, 
so the recovered content may differ from the original. This paper presents \emph{Context Bookmarking} 
(\cbv), a training-free framework for recoverable compression that combines the bounded active context of
compression-based methods with the recoverability of memory-augmented ones. \cbv\ compresses in a 
progressive cascade that removes content in order of increasing semantic cost. Each removed observation remains
accessible through a deterministic pointer that a single \texttt{load} call resolves. 
\cbv\ is evaluated on four long-horizon agent benchmarks, where it leads the strongest irrecoverable baseline on all
four and especially on those with ephemeral observations, which cannot be re-obtained once compressed.
\end{abstract}
 \section{Introduction}
\label{sec:intro}

LLM agents now drive complex real-world workflows. Software engineering agents~\citep{yang2024sweagent,
wang2024openhands} edit and test code across repositories, while research agents~\citep{wei2025browsecomp,
chen2025browsecompplus} mine large document corpora to answer multi-hop queries. These agents operate through
iterative tool use, and as tasks grow more complex, their trajectories grow longer. Long-horizon tasks routinely
require hundreds of actions, and each action often adds thousands of tokens to the message history.
Over the course of a task, the accumulated history exceeds the context window. Once the budget is hit, the agent
cannot proceed without first reducing its history, so context management is a prerequisite for long-horizon
execution~\citep{metr2025}.

\begin{figure}[t]
\centering
\includegraphics[width=\linewidth]{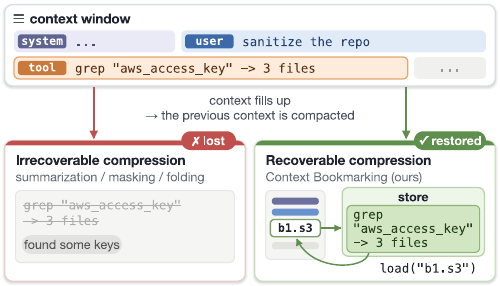}
\caption{Irrecoverable vs  recoverable compression. A coding agent searches a repository and gets an exact list of files that leak API keys, and the context is then compacted. Irrecoverable compression (\eg, summarization, observation masking, Context-Folding) discards the original, so only a vague note survives and the exact file list is gone. Our recoverable compression keeps a typed pointer (\eg, \texttt{"b1.s3"}) in the context and recovers the exact result verbatim through a deterministic \texttt{load("b1.s3")}.}
\label{fig:compression}
\end{figure}

Compression-based methods~\citep{resum2025, memagent2025, sun2025contextfolding, lindenbauer2025complexity} manage
this growth by removing or rewriting old content when the budget is hit. Summarization is the most common compression
strategy and is now the default in production agent harnesses~\citep{anthropic2025claudecode, openai2025codexcli,
openhands2025condensation, cursor2025summarization, langchain2026deepagents}. Observation masking and
Context-Folding~\citep{sun2025contextfolding} follow the same pattern with compression at different granularities.
However, since
each compression step discards the original content permanently, the probability that a critical observation is lost
grows with trajectory length. Once an observation is dropped, the agent must repeat the tool calls and steps to reach
that observation, which itself may be compressed on the next overflow. Figure~\ref{fig:compression} shows this
failure mode. The risk is highest for observations that cannot be re-obtained from the environment once compressed
away, such as a search result or a build log. We call these ephemeral observations.

Memory-augmented methods~\citep{packer2023memgpt, chhikara2025mem0, xu2025amem} resolve the information-loss problem
by pairing the LLM with an external store that retains past content for later lookup. However, the stored content is
often a summary or an extracted fact, and retrieval goes through similarity or graph search, so the recovered content
is approximate rather than exact. For coding tasks, where exact file paths, line numbers, and error messages drive the
next action, approximate recall is insufficient.

In this paper, we propose \emph{Context Bookmarking} (\cbv), a training-free framework for \emph{recoverable
compression} that combines the bounded active context of compression-based methods with the recoverability of
memory-augmented ones. \cbv\ shrinks the working context whenever the context fills, but keeps the original
content in a \emph{bookmark store} $\mathcal{S}$ rather than discarding it. Each removed piece leaves a typed pointer
in the active context, and the agent recovers the original verbatim through \texttt{load}. The agent runs each
subtask in an isolated branch. When the branch closes, a cascade saves tool outputs to $\mathcal{S}$ and replaces
them with pointers, keeping reasoning verbatim. If the budget is still exceeded, the branch transcript is further
summarized into a checkpoint that cites the pointer IDs. The same cascade applies to the main context when needed.

We evaluate \cbv\ on four long-horizon benchmarks, SWE-bench Verified, SWE-bench Pro, TerminalBench~2 (TB2), and
BrowseComp-Plus (BC-Plus). CB leads the strongest irrecoverable baseline on every benchmark, by 1.2 and 0.1 percentage
points (pp) on Verified and Pro and by 5.6 and 3.9 pp on TB2 and BC-Plus, whose observations are ephemeral. With only
a 32K active context, it even exceeds the same agent with the full 200K window on Verified, TB2, and BC-Plus and is
competitive on Pro, because recovering removed observations lets a short context handle as much as a long one.

\paragraph{Contributions.}
\begin{itemize}[leftmargin=*, itemsep=1pt]
    \item We propose Context Bookmarking, a training-free
    framework for recoverable compression via typed pointers and a
    progressive cascade, in which every cascade stage stores what it removes under a pointer that \texttt{load}
    later resolves.
    \item CB leads the strongest irrecoverable baseline on all four long-horizon benchmarks, with the largest gains
    on TB2 and BC-Plus (5.6 and 3.9 pp).
    \item CB costs less than the strongest irrecoverable baseline on every benchmark, since it recovers removed content
through pointers instead of re-exploring and does not rewrite its context at every step.
\end{itemize}

 \section{Related Work}
\label{sec:related}

Modern agents run an iterative reason-act-observe loop~\citep{yang2024sweagent}, appending every tool result
to a growing history. The most active are coding agents~\citep{yang2024sweagent, jimenez2024swebench,
wang2024openhands, wang2024codeact, xia2024agentless, xia2025liveswe} that edit and test repositories and research
agents~\citep{wei2025browsecomp, chen2025browsecompplus, zhou2024webarena, qiao2025webresearcher, li2025webthinker,
wong2025widesearch} that search and read documents to answer multi-hop questions. As task horizons
grow~\citep{metr2025}, this history rapidly exceeds the context window, forcing the agent to manage its context before
continuing.

\subsection{Context Management}

Context management for LLM agents has converged on compression-based strategies that trade information for budget.
These methods are \emph{irrecoverable}, discarding the original observation so it cannot be retrieved once
compressed.

Summarization~\citep{resum2025, memagent2025, lu2025e2esum} replaces old turns with LLM-generated checkpoints
when the context budget is exceeded.
However, each summary rewrites the original content in the LLM's own words, which loses verbatim details such as
exact error messages, file paths, and retrieved passages. On tasks that require exact recall of prior observations,
the loss compounds over repeated compaction cycles.
Observation masking~\citep{lindenbauer2025complexity} keeps the action structure but discards tool outputs, achieving
comparable performance to summarization at lower cost.
Context-Folding~\citep{sun2025contextfolding} offloads subtasks to independent branches that are folded on
completion, achieving 10$\times$ context reduction via an RL-learned fold policy. \cbv\ adopts the same branch
structure and differs in what happens at fold time. Context-Folding replaces the branch content with
an LLM summary, so the original outputs are no longer reachable. For tasks with persistent state (e.g., code on disk),
this is acceptable since the agent can re-read the file. For ephemeral observations, folded content is permanently
lost.
Trajectory reduction~\citep{xiao2026trajectoryreduction} prunes redundant intermediate steps. Dynamic context
windows~\citep{tang2025deepsearch} extend the effective horizon via a dynamic sliding window that compresses distant
tool responses.

Models degrade on recall-heavy inputs as the window grows~\citep{liu2024lost,
hong2025contextrot, hsieh2024ruler}, so enlarging the budget does not eliminate the need for management.

\subsection{Memory-Augmented Management}

A second line of work pairs the LLM with an external store to avoid permanent information loss. This idea shares
motivation with retrieval-augmented generation~\citep{lewis2020rag}.
MemGPT~\citep{packer2023memgpt} treats the LLM as an operating system. When the active window saturates, it
evicts old messages to an external store, keeps a recursive summary of them in context, and lets the agent search
its stores through function calls. However, the
agent reaches evicted content only by searching for it, and archival storage is searched by embedding similarity. A
misranked or partially matched passage can introduce factual errors into the agent's next action. In our setting,
where exact recall of error messages and file paths drives task success, approximate retrieval is insufficient.
Mem0~\citep{chhikara2025mem0} extracts salient facts from each conversation and writes them to a vector database for
cross-session retrieval. A-MEM~\citep{xu2025amem} organizes long-term memories into an evolving graph with keywords
and links between related notes. It keeps the original interaction content but selects notes by similarity. In all
three systems, the recovered content is approximate rather than exact. ReadAgent~\citep{lee2024readagent} compresses a
long input document into gist memories and looks up its original pages on demand. Those pages come from a fixed input
document, whereas \cbv\ stores the agent's own tool outputs and recovers each by its pointer.

\subsection{Long-Context Inputs}

Recursive Language Models~\citep{zhang2025rlm} split long prompts into segments and let the model recursively call
itself over them, targeting long inputs rather than tool-use trajectories. Lossless Context
Management~\citep{voltropy2026lcm} keeps every message and lets the agent expand a summary by its identifier, but it is
evaluated on long-context aggregation rather than on coding or search tasks.
 \section{Method}
\label{sec:method}

\subsection{Problem Setting}
\label{sec:problem}

An LLM agent generates a trajectory $\tau = (a_1, o_1, a_2, o_2, \ldots, a_T, o_T)$, where $a_i$ is the model's output
at step $i$ (reasoning and tool call) and $o_i$ is the corresponding observation (i.e., tool results).
Following ReAct~\citep{yao2022react}, the agent conditions each generation on its active context $C_t \subseteq
\tau_{<t}$, where $\tau_{<t} = (a_1, o_1, \ldots, a_{t-1}, o_{t-1})$ is the full history up to step $t$.
At any point during execution, a compression function $f: C_t \to C'_t$ may be applied, removing content such that
$|C'_t| < |C_t|$.
Any observation $o_j \in C_t \setminus C'_t$ is no longer in the active context $C'_t$ after compression. The agent
cannot predict at compression time which observations will be needed in future steps.

\subsection{Context Bookmarking}
\label{sec:method_overview}

\begin{figure}[t]
\centering
\includegraphics[width=\linewidth]{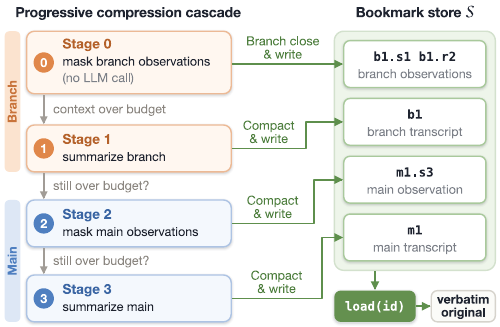}
\caption{The progressive cascade of \cbv. Stage~0 fires when a branch closes and masks each tool output to a typed
pointer. If the budget is still exceeded, the cascade escalates to Stage~1 (summarize the whole branch) and then to the
main-context Stages~2-3. Branch content (Stages~0-1, finished work) is compressed before main content (Stages~2-3),
and masking precedes summarization at each level. Every removed piece is written to the bookmark store $\mathcal{S}$
first, as a single observation (\eg, \texttt{b1.s1}, \texttt{m1.s3}) or a whole transcript (\texttt{b1}, \texttt{m1}). A
later \texttt{load(id)} returns either one verbatim.}
\label{fig:teaser}
\end{figure}

We propose \cb\ (\cbv) to overcome the limitations of irrecoverable compression. \cbv\ compresses the
context while preserving on-demand recovery (Figure~\ref{fig:teaser}):
\begin{gather}
    p^{\text{CB}}_\theta(\tau \mid q) := \prod_{t \in [T]} \pi_\theta\!\left(a_t \mid q,\; C(\tau_{<t},
    \mathcal{S})\right) P\!\left(o_t \mid \tau_{<t}, a_t\right), \notag \\
    \text{where}\quad o(\texttt{load}(id)) = \mathcal{S}[id].
    \label{eq:cb_model}
\end{gather}
Here $C$ is a compression function that shrinks $\tau_{<t}$ to fit within budget while writing every removed piece of
content to an indexed store $\mathcal{S}$ under a typed pointer, and $P(o_t \mid \tau_{<t}, a_t)$ is the environment's
response to action $a_t$. For a \texttt{load} action this response is fixed. The agent can call \texttt{load} on any
pointer visible in $C(\tau_{<t}, \mathcal{S})$ and receive the stored original verbatim as its next observation.

$C$ consists of three components. Through branch isolation, the agent organizes its work into self-contained subtasks.
Each subtask runs in a separate sub-context, and when it ends, its content forms a clean unit for compression. Once a
branch closes, the cascade compresses its content in order of increasing semantic cost, starting from tool outputs and
escalating to reasoning only when necessary. The agent recovers any compressed content on demand through \texttt{load}.

For example, suppose the agent opens a branch to investigate a failing test. Inside the branch, the agent reads the
test file, greps over the source tree, reads a second file, and executes the test. These four observations together
total 25K tokens. On branch close, Stage~0 fires, and all four tool outputs are saved to $\mathcal{S}$ and replaced with
typed pointers (\texttt{b1.r1}, \texttt{b1.s1}, \texttt{b1.r2}, \texttt{b1.t1}), while the reasoning and tool calls
remain verbatim. If the budget is still exceeded, Stage~1 fires, and the entire branch transcript is replaced by a short
summary that cites the pointer IDs. Later, if the agent needs the exact \texttt{grep} output, it calls
\texttt{load("b1.s1")} and receives the original output.

The cascade is ordered to give up as little as possible at each step. It removes the content that is cheapest
to recover before resorting to lossier compression, and compresses finished branches before the still-evolving main
context.

\runin{Branch Isolation.}
\label{sec:branch}
We extend the base tool set with two operations, \texttt{branch} and \texttt{return\_branch}. The agent calls
\texttt{branch} to open a new sub-context for a self-contained subtask, and \texttt{return\_branch} when the subtask is
complete. Branches are not nested. Since the branch runs in its own sub-context, large tool outputs stay in the branch
and never enter the main-context budget.

After $B$ completed branches, the main context grows as
\begin{equation}
    |\tau_{\text{main}}^{(t)}| = |\tau_{\text{base}}| + \sum_{k=1}^{B} |\tilde{\tau}^{b_k}| + |\tau_{\text{recent}}|,
\end{equation}
where $\tilde{\tau}^{b_k}$ is the compressed record of branch $k$ that the cascade produces, and $\tau_{\text{recent}}$
holds the most recent unsummarized turns.

\runin{Progressive Compression Cascade.}
\label{sec:cascade}
The cascade implements $C$ in Equation~\eqref{eq:cb_model} as a four-stage schedule. It fires on every branch close
and additionally when the main context exceeds the budget. Each stage targets content of increasing semantic cost and
fires when the previous stage did not free enough space. At every stage, the removed content is written to
$\mathcal{S}$ before removal.

\emph{Stage 0: Branch observation masking (always on close).}
The branch's raw tool outputs are replaced with typed pointers, while the agent's reasoning and tool calls are kept
verbatim. A pointer has the form \texttt{b}$k$\texttt{.}$\langle$t$\rangle j$, where $k$ is the branch index, the tag
$\langle$t$\rangle$ marks how the output was produced (\texttt{s} for a search or grep result, \texttt{r} for a read
file or opened page, \texttt{t} for a test run, \texttt{e} for a file edit, and \texttt{x} for any other command), and
$j$ is the $j$-th output of that type in the branch. For example, \texttt{b1.s1} is the first search result in
branch~1, and \texttt{b1.x1} is its first other command.
Every observation is stored in $\mathcal{S}$ under its pointer before masking. This step is deterministic and requires
no LLM call.

\emph{Stage 1: Branch transcript summarization (on overflow).}
If the main context still exceeds the budget after Stage~0, the masked branch transcripts $\tilde{\tau}^{b_k}$ not yet
summarized are merged, oldest first, into one rolling summary that cites stored observation IDs (\eg,
\texttt{[b1.s1]}, \texttt{[b1.r2]}). The full masked transcript is written to $\mathcal{S}$ under
\texttt{"b}$k$\texttt{"} before replacement.

\emph{Stage 2: Main observation masking (on overflow).}
If Stage~1 is insufficient, old tool outputs in the main context are replaced with typed pointers. Reasoning and
tool calls are preserved. The most recent observations are always kept. This stage requires no LLM call.

\emph{Stage 3: Main context summarization (on overflow).}
If overflow persists after Stage~2, old main-context turns are summarized into a single structured checkpoint. The
pre-summary transcript is stored in $\mathcal{S}$ under \texttt{"m}$k$\texttt{"}.

\runin{Pointer-Based Access Interface.}
\label{sec:drill_down}
We add one tool, \texttt{load(id)}, which takes a typed pointer and returns the stored content from $\mathcal{S}$
verbatim. The pointers come from the cascade, since every stage that removes content writes it to $\mathcal{S}$ under a
deterministic identifier, and the identifier remains visible in the active context.
The cascade exposes three granularities of recovery. An observation pointer
(\eg, \texttt{b1.s1}) returns a single tool output. A branch pointer (\eg, \texttt{b1}) returns the full Stage~0 masked
transcript of a closed branch, including reasoning and observation pointers. A main-transcript pointer (\eg,
\texttt{m1}) returns the pre-summary main turns that Stage~3 collapsed. Transcript recovery is therefore compositional.
\texttt{load("b1")} returns the masked transcript, and each observation in it is loaded through its own pointer.

\subsection{Discussion}
\label{sec:discussion}

\paragraph{Recoverability.}
A compression function is \emph{recoverable} when the agent can restore every removed piece from the store without
additional environment interaction:
\begin{equation}
    \forall\, o_j \in C_t \setminus C'_t:\; \exists\; a \in \mathcal{A}_t \;\text{s.t.}\;
    o(a) = \mathcal{S}[\text{id}(o_j)],
    \label{eq:recoverable}
\end{equation}
where $\mathcal{A}_t$ is the set of tool calls available to the agent at step $t$. The criterion requires recovery from
the store, not from the environment. Re-reading files is possible in persistent environments but incurs
extra calls and may return different content. The design of \cbv\ satisfies this criterion at every stage of the
cascade. Although we state the criterion over observations for clarity, the same property holds for branch transcripts
and main-context turns, which are restored compositionally from the stored transcript and its observation pointers.
Summarization,
observation masking, and Context-Folding all fail it since they do not store the original content before removal
(Table~\ref{tab:recoverability}).

\begin{table}[t!]
\centering
\small
\begin{tabularx}{\linewidth}{@{}lc>{\raggedright\arraybackslash}X@{}}
\toprule
\textbf{Method} & \textbf{Stored} & \textbf{Recoverable} \\
\midrule
Summarization & No & No \\
Observation Masking & No & No \\
Context-Folding & No & No \\
Mem0 & No & No (extracted facts only) \\
MemGPT, A-MEM & Yes & Partial (search-based, not addressable by pointer) \\
\textbf{Context Bookmarking} & \textbf{Yes} & \textbf{Yes (deterministic)} \\
\bottomrule
\end{tabularx}
\caption{Recoverability of existing context management methods under the recoverability criterion of
Equation~\eqref{eq:recoverable}. \emph{Stored} means the original is written to the store before compression, and
\emph{Recoverable} means removed content can be restored by an agent action.}
\label{tab:recoverability}
\end{table}
 
 \section{Experiments}
\label{sec:experiments}

We focus on three research questions:

\begin{itemize}[leftmargin=*, itemsep=2pt]
\item \textbf{RQ1.} Does recoverable compression improve long-horizon agent performance?
\item \textbf{RQ2.} What drives the performance gap across benchmarks?
\item \textbf{RQ3.} Which components are necessary for effective recovery?
\end{itemize}

The key variable across these benchmarks is \emph{observation ephemerality}. We treat ephemerality as a property of a
trajectory rather than of a benchmark. An observation is ephemeral in a trajectory when the agent needs it later,
compression removed it from the active context, and the environment cannot return it again unchanged. Benchmarks differ
in how often this happens, and RQ2 measures it per task.
\begin{table*}[!t]
\centering
\small
\setlength{\tabcolsep}{9pt}
\begin{tabular}{llccccc}
\toprule
& \textbf{Method} & \textbf{Context} & \textbf{Verified} & \textbf{Pro} & \textbf{TB2} & \textbf{BC-Plus} \\
\midrule
\multirow{3}{*}{\rotatebox[origin=c]{90}{\emph{200K}}}
& ReAct, Sonnet 4.5         & 200K & 71.2 & 49.5 & 43.8 & 55.8 \\
& Leaderboard, Sonnet 4.5   & 200K & 71.4 & 43.6 & 42.8 & n/p  \\
& Leaderboard, Opus 4.6     & 200K & 75.6 & 51.9 & 62.9 & n/p  \\
\midrule
\multirow{5}{*}{\rotatebox[origin=c]{90}{\emph{32K}}}
& ReAct, Sonnet 4.5          & 32K  & 56.4 & 33.0 & 39.3 & 8.2  \\
& Observation Masking        & 32K  & 65.8 & 44.0 & 42.7 & 68.8 \\
& Summarization              & 32K  & 70.8 & 48.6 & 34.8 & 69.4 \\
& Context-Folding            & 32K  & 71.4 & 49.1 & 30.3 & 69.5 \\
\rowcolor{cbgray!15}
& Context Bookmarking        & 32K  & \textbf{72.6} & \textbf{49.2} & \textbf{48.3} & \textbf{73.4} \\
\bottomrule
\end{tabular}
\caption{Resolve rates (\%) on four benchmarks. The top block lists 200K reference points. ReAct is the same
Sonnet~4.5 agent as the 32K rows without compression. Leaderboard rows are published scores using mini-SWE-agent on
SWE-bench Verified (for Sonnet~4.5, the entry marked ``high''), SWE-agent on SWE-bench Pro (mini-SWE-agent with thinking
for Opus~4.6), and Terminus~2 on TerminalBench~2 (n/p, not published). At 32K, ReAct keeps the full history, so a
task fails once it outgrows 32K. Bold marks the best 32K result, which \cbv\ (shaded) reaches on all four
benchmarks, most clearly on TB2 and BC-Plus.}
\label{tab:main}
\end{table*} 
\subsection{Benchmarks}
\label{sec:benchmarks}

We evaluate on four benchmarks, ordered from persistent to ephemeral. On the persistent benchmarks the
codebase and file system persist across turns, so a lost observation can usually be re-obtained by re-reading a file
or re-running a command. This does not mean every observation is persistent. A build trace or test log exists only in
the history and may be critical for completing the task. On the ephemeral benchmarks the critical observations mostly
exist in the agent's interaction history, and once compressed they cannot be re-obtained from the environment.

\paragraph{SWE-bench Verified~(Verified)~\citep{jimenez2024swebench}.}
A human-validated set of real GitHub issues from 12 Python repositories, with 500 instances. The agent edits the
codebase and succeeds when previously-failing tests pass without breaking the existing ones. Many observations
persist
on disk, and missing details can be recovered by re-reading a file or re-running a test at the cost of extra turns.

\paragraph{SWE-bench Pro~(Pro)~\citep{deng2025swebenchpro}.}
A long-horizon software engineering benchmark that requires reasoning across multiple files, evaluated on the
731-instance split. It is in the same regime as Verified, but the longer trajectories give any compaction-related
degradation more room to surface.

\paragraph{TerminalBench~2~(TB2)~\citep{merrill2026terminalbench}.}
89 multi-step CLI tasks across software engineering, ML, security, and system administration. Each task carries a
human-written reference solution and an automated test suite. It is predominantly ephemeral, since shell outputs and
error messages exist only in the trajectory and environment state may change during a task.

\paragraph{BrowseComp-Plus (BC-Plus)~\citep{chen2025browsecompplus}.}
A multi-hop research benchmark over a fixed 100K-document corpus, with 830 evaluation instances. The agent issues
searches, opens individual pages, and produces a short answer, scored by normalized string matching. Each
retrieved passage is observed once, and the only way to see it again is to issue a query that brings it back.

\subsection{Baselines}
\label{sec:baselines}

We compare \cbv\ against three irrecoverable strategies and one unmanaged reference.

\begin{itemize}[nosep,leftmargin=*]
  \item \textbf{Summarization}~\citep{resum2025} replaces old turns with an LLM-generated checkpoint once the context
  exceeds a threshold.
  \item \textbf{Observation Masking}~\citep{lindenbauer2025complexity} keeps the last 5--10 observations as they are
  and replaces older outputs with one-line placeholders, with no LLM call for compression.
  \item \textbf{Context-Folding}~\citep{sun2025contextfolding} folds each branch transcript into the summary the
  branch returns. It is the closest baseline, since both methods are branch-aware, but it is irrecoverable because a
folded branch cannot be read back. We re-implement it without the RL-trained FoldGRPO policy, which requires training an
  open model's weights, so that every method runs training-free on the same closed model for a fair comparison.
  \item \textbf{ReAct}~\citep{yao2022react} keeps all context, as in Context-Folding~\citep{sun2025contextfolding}. We
  run it at the model's native 200K window and at 32K, where a task fails once its context exceeds the budget, as in
  ReSum~\citep{resum2025}.
\end{itemize}
Memory-augmented systems have been evaluated on conversational memory benchmarks (e.g.,
LoCoMo~\cite{maharana2024lococmo}, LongMemEval~\cite{wu2024longmemeval}) rather than on coding or long-horizon tool-use
tasks. We therefore test their recovery mechanisms inside our BC-Plus harness (RQ3), with embedding search as in
A-MEM~\citep{xu2025amem}, BM25 search, re-running the stored call, and a store of references that Summarization can
revisit.

\subsection{Implementation Details}
\label{sec:setting}

\paragraph{Model and inference.} Main experiments use Claude Sonnet~4.5 via Amazon
Bedrock with temperature~0 and parallel tool calls enabled. To test other model sizes, we also run BC-Plus with
Claude Haiku~4.5 on all 830 instances and Claude Opus~4.6 on 500 randomly sampled instances. For the code
benchmarks (Verified, Pro, and TB2),
all methods run on mini-SWE-agent~\citep{yang2024sweagent}, an open-source iterative agent that exposes a single
\texttt{bash(command)} tool inside a Docker container. For BrowseComp-Plus, we use a custom research agent with two
tools. \texttt{search(query, topk)} returns BM25 hits (top-5) over the 100K-document corpus, and
\texttt{open\_page(url)} returns the document text. In both harnesses, all strategies
use the same base tools and differ in how and when they compress context.

\paragraph{Context and resource budgets.} We set \texttt{max\_input\_tokens} from 16K to 200K, following recent
work~\citep{sun2025contextfolding, resum2025}, and report primary results at 32K. The step limit is 250 turns per
instance, the cost limit is \$20 per instance (\$10 on TB2, and \$5 for Summarization on Verified at 16K to
64K), and the maximum number of branches per task is 20 (100 on BC-Plus).

\paragraph{Cascade and framework settings.} Stage~1 merges the branches not yet summarized into one rolling
summary of at most 500 words, Stage~3 compresses
the main transcript to at most 300 words on the code benchmarks, and a last step compacts old turns if the context
still does not fit.
\cbv\ is training-free
and adds three tools (\texttt{branch}, \texttt{return\_branch}, \texttt{load}) to
the existing tool set.
Main results are single runs at temperature~0, which reduces but does not eliminate run-to-run variance. We compare
methods with exact McNemar tests on the same instances.
Evaluation uses the resolve rate (\%) against each
benchmark's official denominator,
with missing evaluations counted as failures.

\subsection{RQ1: Does recoverable compression improve long-horizon agent performance?}
\label{sec:rq1}

\runin{Resolve rates.}
Results at 32K are summarized in Table~\ref{tab:main}. Our method has the highest resolve rate on all four benchmarks,
with the largest margins on TB2 and BC-Plus. On TerminalBench~2 it leads the strongest irrecoverable baseline,
Observation Masking, by 5.6 pp, and over Summarization and
Context-Folding by 13.5 and 18.0 pp ($p\le0.008$). On BrowseComp-Plus, it outperforms the strongest baseline,
Context-Folding, by 3.9 pp, and Summarization by 4.0 pp (both $p\le0.008$). The persistent benchmarks show narrower
gaps. On
Verified and Pro, \cbv\ leads Summarization and Context-Folding by 1.2 to 1.8 pp and 0.1 to 0.6 pp, and
Observation Masking trails it by 6.8 and
5.2 pp. This is expected, since the
codebase persists on disk
and the agent can usually re-read what it lost. With
Haiku~4.5 and Opus~4.6, \cbv\ also has the highest BC-Plus resolve rate (65.2 and 82.0) and leads Summarization by 8.3
and 6.8 pp (both $p<0.001$).

\runin{Comparison to 200K.}
At 32K, our method exceeds ReAct at 200K by 1.4, 4.5, and 17.6 pp on Verified, TB2, and BC-Plus and is competitive
on Pro (Table~\ref{tab:main}). The margin grows with task length, from under 1\% of tasks exceeding 64K on
Verified and Pro to 15\% on TB2 and 63\% on BC-Plus. ReAct never loses an observation but must attend to all of
them, whereas our method keeps the active context short and loads an observation only when needed, which lets a
32K context match the 200K window on short histories and surpass it on long ones. ReAct at 32K trails by 9.0 to
65.2 pp, since 26 to 90\% of tasks outgrow the budget.

\runin{Efficiency.}
\begin{table}[!t]
\centering
\small
\setlength{\tabcolsep}{5.4pt}
\begin{tabular}{lrrrrrr}
\toprule
& \multicolumn{3}{c}{\textbf{Verified}} & \multicolumn{3}{c}{\textbf{Pro}} \\
\cmidrule(lr){2-4} \cmidrule(lr){5-7}
& \$ & Ld & Ops & \$ & Ld & Ops \\
\midrule
\rowcolor{cbgray!15}
CB              & 1.09 & 0.37 &  83.5 & 1.46 & 1.22 & 98.5 \\
Summarization   & 1.10 & 0    &  65.1 & 0.87 & 0    &  60.7 \\
Obs.\ Masking   & 4.09 & 0    &  71.8 & 4.84 & 0    &  76.0 \\
Context-Folding & 2.10 & 0    & 179.2 & 2.57 & 0    & 192.1 \\
\midrule
& \multicolumn{3}{c}{\textbf{TB2}} & \multicolumn{3}{c}{\textbf{BC-Plus}} \\
\cmidrule(lr){2-4} \cmidrule(lr){5-7}
& \$ & Ld & Ops & \$ & Ld & Ops \\
\midrule
\rowcolor{cbgray!15}
CB              & 1.36 & 0.73 &  85.8 & 5.34 & 2.57 & 75.8 \\
Summarization   & 0.82 & 0    &  54.2 & 5.07 & 0    & 79.7 \\
Obs.\ Masking   & 3.17 & 0    &  67.7 & 3.55 & 0    & 44.5 \\
Context-Folding & 0.47 & 0    &  29.9 & 6.31 & 0    & 85.3 \\
\bottomrule
\end{tabular}
\caption{Per-instance efficiency at 32K, with the \cbv\ row shaded. \$ is mean USD per instance, Ld is the mean number
of successful \texttt{load} calls in the main context, and Ops is the mean number of tool calls (bash and branch calls
on the code benchmarks, search and open\_page calls on BC-Plus), counted across main and branch trajectories.}
\label{tab:efficiency}
\end{table}
 \begin{figure}[t]
\centering
\includegraphics[width=\linewidth]{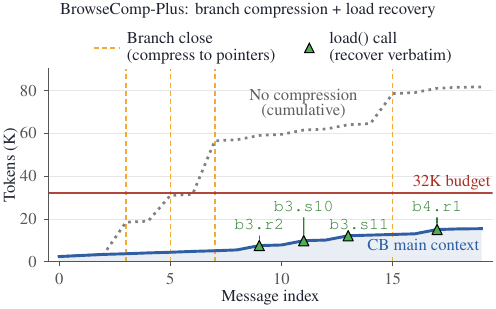}
\caption{Context trajectory for an example BrowseComp-Plus instance (4 branches, 4 \texttt{load} calls, resolved).
Without compression the context would exceed 80K, while \cbv\ stays under 16K. Orange dashed lines mark branch closes
where content is compressed to pointers. Green triangles mark \texttt{load} calls that recover verbatim observations
from the store,
two opened pages (\texttt{b3.r2}, \texttt{b4.r1}) and two search results (\texttt{b3.s10}, \texttt{b3.s11}).}
\label{fig:trajectory}
\end{figure}
Table~\ref{tab:efficiency} reports per-instance cost and tool-call volume. Our method costs less than a third of
Observation Masking on both Verified and Pro, and uses about half the tool calls of Context-Folding on both.
Summarization costs less per instance on Pro and TB2 but resolves fewer tasks. Each
closed branch retains pointers to its prior outputs, hence the next branch does not need to re-discover the same
information. On BC-Plus, Context-Folding issues more search and page calls than \cbv\ (85.3 against 75.8 per task)
and costs more (USD 6.31 against 5.34), yet resolves fewer tasks.
Per solved task, \cbv\ is the cheapest method on Verified (USD 1.50), and on the other benchmarks a baseline costs
less per solved task.
On BC-Plus, our method makes only 2.57 \texttt{load} calls per instance in the main context. The store stays outside the
active context and averages about 300K tokens per BC-Plus task and 18K to 24K on the code benchmarks. A lookup takes
about
0.06\,$\mu$s on BC-Plus, and loaded text is 1.2\% of input tokens there and 0.04 to 0.09\% on the code benchmarks.

\runin{Recovery behavior.}
The agent decides when to call \texttt{load}. Each branch return lists the pointers it created, so the agent can name
the item it needs. On BC-Plus, 72\% of loads come in the first main turn after a branch returns, and 81\% of page loads
open a page that BC-Plus labels as evidence or answer for the query. Of the 221 tasks that \cbv\ failed,
19\% opened such a page but never loaded it, and 44\% loaded one but still answered wrongly. On the
55 tasks that \cbv\ solves and \cbv\ without
\texttt{load} fails, \cbv\ loaded a labeled page in 67\%, against 31\% on the 42 tasks with the
reverse outcome.
In one task that all three baselines and \cbv\ without \texttt{load} fail, the question asks for the first name of an
actor's sibling who is seven years younger. After its fourth branch closes, the agent calls \texttt{load("b4.r2")} and
recovers an interview that names the brother. The name appears in no branch summary, and the agent answers correctly.

\begin{table*}[!t]
\small
\centering
\begin{tabularx}{\textwidth}
    {
      p{0.14\textwidth}
      >{\centering\arraybackslash}X
      >{\centering\arraybackslash}X
      >{\centering\arraybackslash}X
      >{\centering\arraybackslash}X
      >{\centering\arraybackslash}X
      >{\centering\arraybackslash}X
      >{\centering\arraybackslash}X
      >{\centering\arraybackslash}X
      >{\centering\arraybackslash}X
      >{\centering\arraybackslash}X
    }
    \toprule
    & \multicolumn{5}{c}{\textbf{Verified}} & \multicolumn{5}{c}{\textbf{BC-Plus}} \\
    \cmidrule(lr){2-6} \cmidrule(lr){7-11}
    \textbf{Method} & \textbf{16K} & \textbf{32K} & \textbf{64K} & \textbf{128K} & \textbf{200K} & \textbf{16K} & \textbf{32K} & \textbf{64K} & \textbf{128K} & \textbf{200K} \\
    \midrule
    \rowcolor{cbgray!15}
    \cbv\ (ours) & 71.2 & \textbf{72.6} & \textbf{72.4} & 72.0 & 71.0 & \textbf{72.3} &
    \textbf{73.4} & \textbf{71.9} & 69.0 & 70.2 \\
    Summarization      & \textbf{71.4} & 70.8 & 72.2 & 70.8 & 69.2 & 66.7 & 69.4 & 66.7 &
    57.1 & 57.2 \\
    Context-Folding    & \textbf{71.4} & 71.4 & 70.2 & \textbf{72.2} & 71.2 & 67.8 & 69.5 & 70.6 &
    \textbf{69.8} &
    \textbf{70.6} \\
    Obs.\ Masking      & 58.0 & 65.8 & 68.8 & 70.6 & \textbf{71.6} & 69.6 & 68.8 & 61.6 &
    58.8 & 59.4 \\
    \bottomrule
\end{tabularx}
\caption{Resolve rate (\%) across context budgets (16K to 200K) on Verified (persistent) and BC-Plus (ephemeral).}
\label{tab:budget}
\end{table*}

\subsection{RQ2: What drives the performance gap across benchmarks?}
\label{sec:rq2}

\runin{Observation ephemerality.}
The benchmarks split along an ephemerality axis. On the ephemeral
benchmarks, our method improves over the best irrecoverable baseline by 5.6 pp on TB2 and 3.9 pp on BC-Plus. On the
persistent benchmarks, \cbv, Summarization, and Context-Folding stay within 1.8 pp since the agent re-reads from disk
when needed, consistent with our hypothesis
that the codebase itself acts as an external store the agent can re-read.

\runin{Within-benchmark evidence.}
The benchmarks also differ in harness, tools, and answer format, so the split above is an association. Within one
benchmark these factors are fixed. On BC-Plus, we mark a task when \cbv\ without \texttt{load} opened a labeled evidence
or answer page and later compressed it out of context (730 of 830 tasks). On these tasks \cbv\ leads Summarization by
4.4 pp ($p=0.001$), against 1.0 pp on the other 100. On TB2, \cbv\ leads Observation
Masking by 14.0 pp ($p=0.065$) on the 50 tasks where later edits made compressed command
outputs stale, against $-5.1$ pp on the other 39.

\runin{Budget sensitivity.}
Table~\ref{tab:budget} reports results from 16K to 200K. At 16K, our method still achieves 71.2 on Verified and
72.3 on BC-Plus, while Observation Masking drops to 58.0 on Verified and Summarization and Context-Folding reach 71.4.
From 128K onward, Verified saturates and all methods cluster in a narrow band, since the persistent codebase can be
re-read regardless of compression quality. On BC-Plus, \cbv\ leads Summarization and Observation Masking at every
budget, and the gaps widen to 11.9 and 10.2 pp at 128K. Both drop at long budgets, consistent with recall degradation
at very long context~\citep{liu2024lost}, while Stage~0 keeps \cbv's working context bounded
(Figure~\ref{fig:trajectory}) and \texttt{load} recovers what is still lost. Against Context-Folding, \cbv\ leads at
16K and 32K and by 1.3 pp at 64K, and at 128K and 200K, where Context-Folding never summarizes its main context, it
scores 0.8 and 0.4 pp above \cbv. In practice, 32K suffices for the benefit of \cbv.

\subsection{RQ3: Which components are necessary for effective recovery?}
\label{sec:rq3}

Table~\ref{tab:ablation_three} decomposes our framework into branch isolation, \texttt{load}, and the progressive
cascade. On Verified the variants cluster in a narrow band, with the full \cbv\ highest. The
``+ branch'' row is our Context-Folding baseline, which scores 69.5 on BC-Plus, level with Summarization (69.4). In ``+
branch + \texttt{load}'',
each branch
writes its
own summary with item IDs that \texttt{load} resolves, without Stage~0 masking or the cascade. It reaches 72.8\%,
and
the full \cbv\ 73.4\%. With branches and cascade fixed, \cbv\ without \texttt{load} reaches 71.8\%, 2.4 pp above
Summarization, and adding \texttt{load} raises it by 1.6 pp more, the same gain as on Verified (71.0 to 72.6).
Removing only Stage~1 or only Stage~2 lowers BC-Plus by 1.3 and 1.4 pp, as the next stage takes over.

\begin{table}[!t]
\small
\centering
\setlength{\tabcolsep}{2.5pt}
\begin{tabular}{lccccc}
    \toprule
    & & & & \textbf{Ver} & \textbf{BC+} \\
    \cmidrule(lr){5-5} \cmidrule(lr){6-6}
    Variant & Br. & Cas. & Ld. & Acc & Acc \\
    \midrule
    Baseline                                        & \xmark & \xmark & \xmark & 70.8 & 69.4 \\
    + \texttt{load}                                 & \xmark & \xmark & \cmark & 71.0 & 68.9 \\
    + branch (Context-Folding)                      & \cmark & \xmark & \xmark & 71.4 & 69.5 \\
    + branch + \texttt{load}                        & \cmark & \xmark & \cmark & 72.4 & 72.8 \\
    + branch + cascade                              & \cmark & \cmark & \xmark & 71.0 & 71.8 \\
    \rowcolor{cbgray!15}
    + branch + cascade + \texttt{load} (\cbv) & \cmark & \cmark & \cmark & \textbf{72.6} & \textbf{73.4} \\
    \bottomrule
\end{tabular}
\caption{Component ablation on Verified (Ver) and BC-Plus (BC+) at 32K. Br.\ denotes branch isolation, Cas.\ the
cascade (Stage~0 masking on branch return and the overflow Stages~1-3), and Ld.\ the \texttt{load} tool.
The ``+ branch'' row is the Context-Folding baseline, and ``+ \texttt{load}'' is Summarization with \texttt{load} over
its stored steps.}
\label{tab:ablation_three}
\end{table}
 
\runin{Pointer lookup vs.\ search and revisiting.}
On BC-Plus, keeping \cbv's branches and cascade but replacing \texttt{load} with embedding or BM25 search over the same
store scores 69.4 and 71.9, and re-running the stored tool call scores 71.7, against 73.4 for \cbv. Summarization
with search over its own original outputs scores 69.2 to 69.5, and with the query and URL of each compressed
observation for revisiting 70.4.
Search returns approximate matches, and a revisit returns the current
source rather than the content the agent saw, and 34\% of the 2,411 re-executed calls returned different
content (89\% of re-issued searches).

 \section{Conclusion}
\label{sec:conclusion}

In this paper, we have proposed \cb\ (\cbv), a training-free framework that makes context compression recoverable for
long-horizon LLM agents. Through the progressive cascade and the typed-pointer recovery interface, our
method leads the strongest irrecoverable baseline on all four benchmarks at 32K, with the largest
gains on tasks
where critical
observations cannot be re-obtained from the environment, and its lead over Summarization on BC-Plus holds with
Haiku~4.5 and Opus~4.6. On Verified and Pro it also uses about half the tool calls of Context-Folding, the
other branch-aware method. Since the framework only adds tools and does not modify the model, it can be added to other
tool-use agents, and we plan to extend it to other scaffolds, model families, and task domains.

\bibliography{main}

\appendix
\setcounter{secnumdepth}{1}
\setcounter{table}{0}\renewcommand{\thetable}{A\arabic{table}}
\setcounter{figure}{0}\renewcommand{\thefigure}{A\arabic{figure}}

\section{Method Details}
\label{app:method}

This appendix describes \cbv\ at the level used in the paper.  The method
treats a long agent trajectory as a sequence of reasoning steps, tool calls,
and tool observations.  Whenever content is removed from the active context,
the removed content is first written to a bookmark store $\mathcal{S}$ under a
deterministic typed pointer.  The active context keeps the pointer, and the
agent can later recover the stored content with \texttt{load(id)}.

\paragraph{Cascade pseudocode.}
{
\footnotesize
\begin{algorithmic}[1]
\STATE \textbf{Input:} active context $\tau$, budget $C$, bookmark store $\mathcal{S}$
\STATE \textbf{Output:} compressed context $\tau'$ with $|\tau'| \leq C$
\STATE $\tau' \gets \tau$
\STATE \textbf{Stage 0: Branch observation masking.}
\FOR{each completed branch $b_k$}
    \FOR{each tool observation $o_j$ in $b_k$}
        \STATE Assign a typed pointer such as \texttt{b}$k$\texttt{.s}$j$ or \texttt{b}$k$\texttt{.r}$j$
        \STATE Store the original observation: $\mathcal{S}[\text{id}(o_j)] \gets o_j$
        \STATE Replace $o_j$ in the branch record with the pointer
    \ENDFOR
\ENDFOR
\IF{$|\tau'| \leq C$} \RETURN $\tau'$ \ENDIF
\STATE \textbf{Stage 1: Branch transcript summarization.}
\FOR{each masked branch transcript $b_k$ not yet summarized, oldest first}
    \STATE Store the masked transcript under \texttt{b}$k$
\ENDFOR
\STATE Merge these transcripts into one rolling summary that cites their item pointers
\IF{$|\tau'| \leq C$} \RETURN $\tau'$ \ENDIF
\STATE \textbf{Stage 2: Main observation masking.}
\STATE Mask older main-context observations into \texttt{m}$k$\texttt{.*} pointers, preserving reasoning and tool calls
\IF{$|\tau'| \leq C$} \RETURN $\tau'$ \ENDIF
\STATE \textbf{Stage 3: Main transcript summarization.}
\STATE Store the pre-summary main transcript under \texttt{m}$k$ and replace old turns with a compact checkpoint
\IF{$|\tau'| \leq C$} \RETURN $\tau'$ \ENDIF
\STATE \textbf{Last resort:} apply aggressive compaction to the oldest remaining context
\RETURN $\tau'$
\end{algorithmic}
}

\paragraph{Ordering.}
The cascade compresses finished branch content before the still-evolving main
context, and masks observations before summarizing reasoning.  This order gives
up the cheapest-to-recover material first.  Stage~0 is deterministic and
requires no LLM call, and later stages are invoked only when more space is needed.

\paragraph{Branch masking and recovery example.}
When a branch completes, \cbv\ keeps the reasoning and actions but replaces
large observations with typed pointers.  A compact branch record can look like
this:

\begin{Verbatim}[fontsize=\scriptsize]
THOUGHT: I need to find where RegexValidator is defined.
ACTION: bash("grep -R 'RegexValidator' /app")
  -> (Output: 87 lines, saved in b1.s1)

THOUGHT: Now I should inspect the validator implementation.
ACTION: bash("sed -n '1,120p' validators.py")
  -> (Output: 120 lines, saved in b1.r1)

THOUGHT: The failing path is in the regex compilation branch.
ACTION: bash("sed -i 's/compile(p)/compile(p, re.U)/'
  validators.py && git diff --stat")
  -> (Output: 2 lines, saved in b1.e1)
\end{Verbatim}

The active context now contains the high-level reasoning chain plus pointers.
If the exact grep output or file contents become relevant later, the agent can
call:
\begin{itemize}[leftmargin=*, itemsep=2pt]
    \item \texttt{load(id="b1")} for the full masked branch transcript,
    \item \texttt{load(id="b1.s1")} for the stored search output,
    \item \texttt{load(id="b1.r1")} for the corresponding file-read item.
\end{itemize}

\paragraph{How the context stays small.}
Figure~\ref{fig:trajectory} shows an example BC-Plus instance. Four branches accumulate over 80K tokens of
search
results and page content. On each branch close, observations are replaced with typed pointers, and only the compressed
summaries enter the main context. After branches close, the agent selectively recovers specific observations through
\texttt{load}. The cascade keeps the main context under 16K throughout.

\paragraph{Qualitative example: when \texttt{load} determines the answer.}
We illustrate with a BC-Plus instance that Summarization, Observation Masking, Context-Folding and \cbv\ without
\texttt{load} all fail. The question describes an actor who began acting in the 1970s, had a breakthrough in a Steven
Spielberg film and voiced a role in an Academy Award-winning animation, and asks for the first name of the actor's
sibling who is seven years younger. The \cbv\ agent opens four branches over seven turns. The first three examine Drew
Barrymore and Christian Bale without confirming either, and Branch~4 identifies Alfred Molina. After Branch~4 closes,
the agent calls \texttt{load("b4.r1")} and \texttt{load("b4.r2")} to recover the two pages the branch opened. The
second, an interview, states ``My brother, Roberto, who's seven years younger''. The name appears in no branch summary,
only in the loaded page, and the agent submits the correct answer.

\paragraph{Pointer types.}
\cbv\ uses typed IDs so the active context tells the agent what kind of
information can be recovered:

\begin{center}
\scriptsize
\begin{tabular}{@{}p{0.15\linewidth}p{0.24\linewidth}p{0.48\linewidth}@{}}
\toprule
\textbf{Pointer} & \textbf{Meaning} & \textbf{Typical source}\\
\midrule
\texttt{b1.s1} & search result & \texttt{grep}, \texttt{find}, retrieval search\\
\texttt{b1.r1} & read/opened content & file reads, opened pages\\
\texttt{b1.t1} & test result & unit tests or benchmark checks\\
\texttt{b1.e1} & file edit result & patching\\
\texttt{b1.x1} & other command result & any other shell command\\
\texttt{b1} & branch transcript & masked branch reasoning and actions\\
\texttt{m1} & main transcript & masked main-context turns before summary\\
\bottomrule
\end{tabular}
\end{center}

The exact pointer names are deterministic within a run.  Observation-level
pointers recover a single stored output, while branch- and main-level pointers
recover the larger masked transcript that was summarized out of the active
context. Table~\ref{tab:hierarchy} lists the granularity that each cascade stage exposes.

\begin{table}[t!]
\fontsize{8.5}{10}\selectfont
\centering
\small
\setlength{\tabcolsep}{2pt}
\begin{tabularx}{\linewidth}{@{}cl>{\raggedright\arraybackslash}X@{}}
\toprule
\textbf{Stage} & \textbf{Pointer} & \textbf{Returns} \\
\midrule
0 & \texttt{load("b1.s1")} & Single branch tool output verbatim \\
1 & \texttt{load("b1")} & Full masked branch transcript (reasoning + actions + observation pointers) \\
2 & \texttt{load("m1.s3")} & Single main-context tool output verbatim \\
3 & \texttt{load("m1")} & Pre-summary main-context turns (full reasoning before Stage~3 fired) \\
\bottomrule
\end{tabularx}
\caption{Recovery granularities exposed by \texttt{load}, one per cascade stage.}
\label{tab:hierarchy}
\end{table}
 
\section{Implementation Details}
\label{app:recipe}

The following recipe is sufficient to reproduce \cbv\ in another tool-use
agent scaffold.

\paragraph{Tool interface.}
Expose the ordinary execution tool plus three CB tools,
\texttt{branch(description)}, \texttt{return\_branch()}, and
\texttt{load(id)}.  In main context, the agent may call \texttt{bash},
\texttt{branch}, and \texttt{load}, and inside a branch it may call
\texttt{bash}, \texttt{return\_branch}, and \texttt{load}.  Branches are single-level, so a branch does not open
another branch.

\paragraph{Branch state.}
Run each branch in an isolated sub-context seeded by the system prompt, the
task prompt, the branch description, and a compact list of previously available
items.  When a branch returns, parse its assistant messages and tool results in
order.  Preserve assistant reasoning and tool calls, but replace every tool
observation with a line that records the output length and typed pointer.

\paragraph{Bookmark store.}
Maintain a key-value store $\mathcal{S}$ for removed content.  For branch
$b_k$, store observation items as \texttt{b}$k$\texttt{.s}$j$,
\texttt{b}$k$\texttt{.r}$j$, \texttt{b}$k$\texttt{.t}$j$,
\texttt{b}$k$\texttt{.e}$j$, or \texttt{b}$k$\texttt{.x}$j$.  Store the full
masked branch transcript as \texttt{b}$k$.  For main-context compression, use
analogous \texttt{m}$k$\texttt{.*} observation IDs and store the masked main
transcript as \texttt{m}$k$ before summarizing it.

\paragraph{\texttt{load} semantics.}
\texttt{load(id="b1")} returns the masked branch transcript, and an observation ID returns the stored observation
verbatim. On Verified and TB2, a long output is returned cut to at most 2,000 characters and 50 lines, and a file-read
ID re-reads the file from the workspace. A side-by-side rerun of both load settings on Verified, TB2 and the Pro tasks
where they differ gives the same resolve rate (+0.8 pp pooled, $p=0.39$). On Pro, \cbv\ uses the same default prompt as
Summarization and Observation
Masking.

\paragraph{Overflow handling.}
On the code benchmarks, the cascade runs when a model query exceeds the budget. Branch transcript summarization, main
observation masking (at most once per run), main transcript summarization, and last-resort compaction are applied in
that order, and the query is retried after each step until it fits. A \texttt{load} whose result exceeds the remaining
budget is handled the same way. Masking and summarization act on all main-context content except the four most recent
messages. An open branch is warned when its context reaches 85\% of the budget and is closed at 99\%. On BC-Plus, the
same steps run before a main query once the context exceeds 60\% of the budget. Branch contexts there are not
compressed, and a branch ends when the model stops calling tools or after 15 turns. The BC-Plus Summarization
baseline compacts only once the context exceeds the budget, and keeps the last two turns. Branch-summary input uses the
previous rolling summary, the new masked branch transcript, and the branch item list. Long branch transcripts
are truncated by keeping their head and tail up to a total of 10,000
characters.

\paragraph{Numerical settings.}
Use temperature 0.0, parallel tool calls, a 32K primary context budget, 250
maximum turns per instance, 20 maximum branches (100 on BC-Plus), and a \$20 per-instance cost cap (\$10 on TB2). 
Ordinary tool observations longer than 10,000 characters are represented
by a head and tail of 5,000 characters each before any CB-specific masking.
The branch-summary prompt asks for at most 500 words, so the implementation should
allocate enough generation budget for that summary.

\section{Experiment Details}
\label{app:repro}

\paragraph{Model and decoding.}
All main experiments use \texttt{claude-sonnet-4-5-20250929} via Amazon
Bedrock with temperature 0.0 and parallel tool calls enabled.  Prompt caching
uses \texttt{set\_cache\_control: default\_end}. It does not change the
model-visible prefix and therefore does not affect accuracy.

\paragraph{Budgets.}
Primary reported results use a 32K input-context budget.  The per-instance
limits are 250 turns, a maximum of 20 branches (100 on BC-Plus), and a \$20 cost cap. On TB2 the cap is \$10 for every
method, and it ended five Observation Masking tasks and one \cbv\ task. On Verified, Summarization at 16K to 64K
and Summarization with \texttt{load} ran with a \$5 cap, which ended one instance of the latter. On Verified at 64K to
200K, Observation Masking and Context-Folding begin compressing once the context reaches 32K, while the budget
sets the maximum model input.  Budget
sensitivity experiments also evaluate 16K, 64K, 128K, and 200K settings. ReAct at 32K replays each ReAct 200K run and
counts the task as failed at the first call whose context exceeds 32K, measured with the same token counter that sets
the budget of the other methods. A run with a hard 32K limit is identical up to that call. On BC-Plus, where saved
trajectories shorten tool outputs, the contexts are rebuilt by re-running the recorded search and page calls.

\paragraph{Benchmarks.}
We evaluate on SWE-bench Verified, SWE-bench Pro, TerminalBench~2, and
BrowseComp-Plus.  Results are reported as resolve rate against each benchmark's
official denominator, with missing evaluations counted as failures.  All
runs use temperature~0, which reduces but does not eliminate run-to-run variance. We therefore compare methods with
paired exact McNemar tests.

\paragraph{Evaluation harnesses.}
On the three code benchmarks, every method, including ReAct, runs in one harness built on mini-SWE-agent v2.1.0
(\url{https://github.com/SWE-agent/mini-swe-agent}), so all methods share the agent loop, model settings, and
environment and differ only in how they manage context. SWE-bench Verified uses the official
\texttt{princeton-nlp/SWE-bench\_Verified} Docker-backed harness.  SWE-bench
Pro uses \texttt{ScaleAI/SWE-bench\_Pro} with the official runner and Docker
images.  TerminalBench~2 uses the Harbor evaluation framework.  BrowseComp-Plus
uses the fixed corpus release with BM25 retrieval. After Unicode, case, punctuation and whitespace
normalization, an answer counts as correct when it equals the gold answer, contains it, is contained in it (if longer
than three characters), or has the same multiset of content words.

\paragraph{BrowseComp-Plus retrieval.}
BrowseComp-Plus uses BM25 retrieval over the fixed 100K-document corpus.  The search tool returns the top five hits per
query. The index covers the first 10,000
characters of each document, and \texttt{open\_page} truncates a document to 4,096 words. Opened pages are treated as
recoverable observations once they have been bookmarked.

\section{Limitations}
\label{app:limitations}

\paragraph{Summary loss.}
The bookmark store makes removed observations recoverable, but the summaries
that remain in active context are still LLM-generated and lossy.  The method
therefore relies on summaries to expose useful pointers, and on \texttt{load}
to recover exact details when needed.

\paragraph{Tool-following models.}
\cbv\ relies on the model to open branches and to name the pointers it needs. A model that does not follow the
\texttt{branch} and \texttt{load} tool protocol gains little from it, so the results here hold for models that use
these tools as instructed.

\paragraph{Persistent environments.}
In coding benchmarks, files remain on disk and can often be re-read even if an
old observation was compressed.  This makes recoverability less critical than
on ephemeral benchmarks, but still useful for test logs, search traces, and
multi-branch coordination.

\paragraph{Ephemeral environments.}
In BrowseComp-Plus and many TerminalBench~2 tasks, observations often exist
only in the trajectory.  Once an irrecoverable baseline summarizes or drops
such content, the exact text may be impossible to reconstruct.  This is the
regime that \cbv's pointer-based recovery targets, and where \cbv\ gains most over the irrecoverable
baselines.

\section{Prompt Templates}
\label{app:prompt}

For reproducibility, we include the reusable prompt templates used by \cbv.
Benchmark-specific task text is inserted separately by the evaluation harness. The instance template below is the
one used on Verified. On Pro, it uses \texttt{/app} as the working directory, and its line on READ items reads ``load
returns the output exactly as it was when recorded. To see a file's current state, read it again with bash.'' The
BrowseComp-Plus prompts at the end are those of
\cbv\ on BC-Plus, and the question replaces \texttt{\{question\}}.

\noindent\textbf{Agent system prompt.}
\begin{PromptBlock}
You are a helpful assistant that can interact with a computer shell to solve programming tasks.

You have access to the following tools:
- bash: Execute bash commands
- branch: Create exploration context for investigating code
- return_branch: Exit branch (you'll be asked to write a structured summary)
- load: Load branch overview or item details from previous explorations (available in BOTH main and branch)

Include a THOUGHT section before your tool call(s) where you explain your reasoning process.
Format your response as shown in <format_example>.

<format_example>
THOUGHT: Your reasoning and analysis here

[tool call(s)]
</format_example>
\end{PromptBlock}

\noindent\textbf{Instance template.}
\begin{PromptBlock}
<pr_description>
Consider the following PR description:
{{task}}
</pr_description>

<instructions>
# Task Instructions

## Overview

You're a software engineer interacting continuously with a
computer by submitting commands.
You'll be helping implement necessary changes to meet
requirements in the PR description.
Your task is specifically to make changes to non-test
files in the current directory in order to fix the issue
described in the PR description in a way that is general
and consistent with the codebase.
<IMPORTANT>This is an interactive process where you will think and issue AT LEAST ONE command, see the result, then think and issue your next command(s).</IMPORTANT>

## Important Boundaries

- MODIFY: Regular source code files in /testbed (this is the
working directory for all your subsequent commands)
- DO NOT MODIFY: Tests, configuration files
(pyproject.toml, setup.cfg, etc.)

## Available Tools

In addition to bash, you have tools for structured
exploration:

- **bash(command):** Execute bash commands
- **branch(description):** Start an exploration branch
(isolated context for investigation or coding)
- **return_branch():** Exit branch — you'll be prompted to
write a structured summary
- **load(id="b1"):** Load full branch transcript (thoughts
+ actions + masked observations)
- **load(id="b1.s1"):** Load full output of a specific
masked observation

## Recommended Workflow

1. Analyze the codebase by finding and reading relevant files
2. Create a script to reproduce the issue
3. Edit the source code to resolve the issue
4. Verify your fix works by running your script again
5. Test edge cases to ensure your fix is robust
Use **branches** for exploration and work. Branches
compress their context on return, keeping main clean for
final steps. Use **load(id=...)** to recall specific
details from previous branches.

## Branch Rules

- Use branch() for ALL exploration and coding work
- NEVER run tests in branches -- only discover test names
and prepare commands
- Run ALL tests in MAIN context where they are visible and
verifiable
- Call return_branch() when the subtask is complete
- When you call return_branch(), the system will ask you
to write a structured summary of your work
- branch/return_branch must be the ONLY action in that
response
- Must return_branch before submitting

## Branch Compaction

When a branch completes, you'll see ALL actions with
observations masked:

```
✓ Branch completed: "Explore codebase and understand the
issue"

Step 1: grep -r "RegexValidator" /testbed/
  → (Output: 15 lines, saved in b1.s1)
Step 2: cat validators.py | head -50
  → (Output: 50 lines, saved in b1.r1)
Step 3: sed -i 's/compile(pattern)/compile(pattern,
re.UNICODE)/' validators.py
  → (ok, no output)

3 actions available via load(id="b1")
```

If a branch gets further compressed (summarized due to
context limits), you can still drill down:
- Use `load(id="b1")` to see the full masked transcript
(thoughts + actions)
- Use `load(id="b1.s1")` to drill into a specific item's
full details
- **READ items re-read the file from disk** -- you always
get the current state, not a stale cache

## Plan System

Optionally track your progress with <plan> tags in
return_branch (numbered steps):
```
<plan>
1. Find where RegexValidator handles Unicode
2. Add re.UNICODE flag to regex compilation
3. Run test_validators to verify fix
</plan>
```

Mark steps done: `<plan_done step="1">Found in
validators.py:18-45</plan_done>`

Pending plan steps are shown at the start of each branch.
Use the plan to track progress
and avoid repeating failed approaches.

## Command Execution Rules

You are operating in an environment where

1. You issue at least one command
2. The system executes the command(s) in a subshell
3. You see the result(s)
4. You write your next command(s)

Each response should include:

1. **Reasoning text** where you explain your analysis and
plan
2. At least one tool call with your command

**CRITICAL REQUIREMENTS:**

- Your response SHOULD include reasoning text explaining
what you're doing
- Your response MUST include AT LEAST ONE tool call. You
can make MULTIPLE tool calls in a single response when the
commands are independent.
- Directory or environment variable changes are not
persistent. Every action is executed in a new subshell.
- However, you can prefix any action with `cd /path/to/dir
&& ...` or write/load environment variables from files

## Environment Details

- You have a full Linux shell environment
- Always use non-interactive flags (-y, -f) for commands
- Avoid interactive tools like vi, nano, or any that
require user input
- You can use bash commands or invoke any tool that is
available in the environment

## Fix Implementation

<IMPORTANT>Only change what is broken.</IMPORTANT>

1. Identify which specific component is broken
2. Change ONLY that component
3. Do NOT modify components that are working correctly

Working code has existing tests that depend on its
behavior. Unnecessary changes risk breaking those tests.

## Submission

When you've completed your work, you MUST submit your
changes as a git patch.
Follow these steps IN ORDER, with SEPARATE commands:

Step 1: Create the patch file
Run `git diff -- path/to/file1 path/to/file2 > patch.txt`
listing only the source files you modified.
Do NOT commit your changes.

<IMPORTANT>
The patch must only contain changes to the specific source
files you modified to fix the issue.
Do not submit file creations or changes to any of the
following files:

- test and reproduction files
- helper scripts, tests, or tools that you created
- installation, build, packaging, configuration, or setup
scripts unless they are directly part of the issue you
were fixing (you can assume that the environment is
already set up for your client)
- binary or compiled files
</IMPORTANT>

Step 2: Verify your patch
Inspect patch.txt to confirm it only contains your
intended changes and headers show `--- a/` and `+++ b/`
paths.

Step 3: Submit (EXACT command required)
You MUST use this EXACT command to submit:

```bash
echo COMPLETE_TASK_AND_SUBMIT_FINAL_OUTPUT && cat
patch.txt
```

If the command fails (nonzero exit status), it will not
submit.

<CRITICAL>
- Creating/viewing the patch and submitting it MUST be
separate commands (not combined with &&).
- If you modify patch.txt after verifying, you SHOULD
verify again before submitting.
- You CANNOT continue working (reading, editing, testing)
in any way on this task after submitting.
</CRITICAL>
</instructions>
\end{PromptBlock}

\noindent\textbf{Branch-summary prompt.}
\begin{PromptBlock}
You maintain a rolling summary for a software engineering agent working on a task.

<task>
{task_text}
</task>

<current_rolling_summary>
{current_summary}
</current_rolling_summary>

<new_branch>
Branch {b_prefix}: new findings to integrate.
Transcript:
{transcript_input}

Items in this branch:
{items_text}
</new_branch>

Update the rolling summary to integrate Branch {b_prefix}.

Rules:
- Preserve findings from previous branches that are still relevant.
- Add new findings from {b_prefix} with [{b_prefix}.s1], [{b_prefix}.r1], etc. citations.
- Link branches when they share context (e.g., "b3 modified file that b1 discovered").
- Drop outdated or superseded info.
- Always cite item IDs so the agent can load() details later.

Format (max 500 words):
COMPLETED: Sub-tasks across all branches with [step_id] citations.
FINDINGS: Key discoveries -- files, functions, values with [step_id] citations.
CURRENT_STATE: What's been modified, current approach, test status.
PENDING: Key remaining work.
\end{PromptBlock}

\noindent\textbf{Observation template.}
\begin{PromptBlock}
{% if output.get('context_status') -%}
<context_status>{{output.get('context_status')}}</context_status>
{% endif -%}
{% if output.get('branch_description') -%}
<branch_description>{{output.get('branch_description')}}</branch_description>
{% endif -%}
{% if output.get('exception_info') -%}
<exception>{{output.get('exception_info')}}</exception>
{% endif -%}
<returncode>{{output.get('returncode', 0)}}</returncode>
{% if output.get('output', '') | length < 10000 -%}
<output>
{{ output.get('output', '') -}}
</output>
{%- else -%}
<warning>
The output of your last command was too long.
Please try a different command that produces less output.
If you're looking at a file you can try use head, tail or sed to view a smaller number of lines selectively.
If you're using grep or find and it produced too much output, you can use a more selective search pattern.
If you really need to see something from the full command's output, you can redirect output to a file and then search in that file.
</warning>
{%- set elided_chars = output.get('output', '') | length - 10000 -%}
{% set half = 10000 // 2 %}
<output_head>
{{ output.get('output', '')[:half] }}
</output_head>
<elided_chars>
{{ elided_chars }} characters elided
</elided_chars>
<output_tail>
{{ output.get('output', '')[-half:] }}
</output_tail>
{%- endif -%}
\end{PromptBlock}

\noindent\textbf{BrowseComp-Plus agent system prompt.}
\begin{PromptBlock}
You are a focused research agent answering questions by searching a document corpus.

You operate in two modes: **MAIN** and **BRANCH**.

### **MODE: MAIN**
As MAIN, you are the research strategist. **You CANNOT search directly.** All research must be delegated to branches.

Your tools: `branch`, `load`, `finish` (NO search/open_page).

Workflow: **Plan → Branch → Review → Iterate → Submit**.

1. **Plan** — Analyze the query. Identify 2-5 research sub-tasks. Create a verification checklist.
2. **Branch** — Delegate each sub-task via `branch(description)`. Give specific, clear descriptions.
3. **Review** — After each branch returns, review the masked transcript. All your reasoning and actions are preserved; only raw tool outputs are masked. Use load('b1.s1') to see specific outputs if needed.
4. **Iterate** — If gaps remain, findings are inconclusive, or a hypothesis failed, create new targeted branches with alternative angles. If [Pending] flags looping, follow those alternatives.
5. **Submit** — Once all checklist items verified, use `finish` with answer + explanation + confidence.

### **MODE: BRANCH**
As BRANCH, you are a focused task executor with search tools. You inherit the full main context so you know what has been done.

Your tools: `search`, `open_page`.

1. **Research** — Use search/open_page iteratively. Always open pages for promising results — snippets are insufficient.
2. **Be focused** — Complete your assigned sub-task in 2-5 search/read actions. When you have enough information, stop calling tools and state your findings clearly.

### **Branch Compaction**
When a branch completes, you'll see ALL actions with observations masked:

```
✓ Branch b1 (Investigate candidate X) completed.

THOUGHT: I'll search for X's founding date...

Action: search("X biography founding date")
  → (Output: 27 lines, saved in b1.s1)
Action: open_page(docid=12345)
  → (Output: 150 lines, saved in b1.r1)

THOUGHT: X was founded in 1988 and matches 3 of 4 criteria.

2 actions available via load(id="b1")
```

If a branch gets further compressed, use load('b1') for full transcript, load('b1.s1') for specific outputs.

### **Key Search Strategy**
- If blocked/looping, re-strategize and try alternative approaches.
- Use specific names, dates, and identifiers in queries.
- When a result looks relevant, open the page — snippets are often insufficient.
- Cross-verify key facts with a second source before submitting.
- If a result partially fits but contradicts any criterion, rule it out and keep searching.
- If a criterion can't be confirmed but isn't contradicted, treat it as unverified not failed.

### **Context Management**
Your context is managed with progressive compression:
1. **Branch masking** — Branch outputs are mechanically masked (thoughts + actions preserved, raw outputs masked with load IDs).
2. **Branch compression** — Older branches LLM-summarized when context fills. Use load('b1') for full transcript.
3. **Main turn summary** — Oldest main turns absorbed into [Research Summary]. Use load('m1') for pre-summary transcript.
4. **Truncation** — Last resort.

After compression, re-read the summary and [Pending] section. If the current approach has failed repeatedly, try a concrete alternative angle.
After each compression: load("overview") shows all stored steps with labels. load("sN") or load("rN") gets full details for any step.
\end{PromptBlock}

\noindent\textbf{BrowseComp-Plus question template.}
\begin{PromptBlock}
Answer the following question by searching the document corpus.

Question: {question}

Start by analyzing the question and listing your research sub-tasks, then search. Submit with finish() when confident.
\end{PromptBlock}

\noindent\textbf{BrowseComp-Plus branch-summary prompt.}
\begin{PromptBlock}
You maintain a rolling summary for a search agent answering a question.

<question>
{question}
</question>

<current_rolling_summary>
{current_summary}
</current_rolling_summary>

<new_branch>
Branch {bid}: "{description}"
Transcript:
{masked_transcript}
</new_branch>

Update the rolling summary to integrate Branch {bid}.

Rules:
- Preserve findings from previous branches still relevant.
- Add new findings from {bid} with citations like [{bid}.s1], [{bid}.r1].
- Link branches (e.g., "b3 confirmed what b1 discovered about X").
- Drop outdated or superseded info.
- Keep citations so the agent can load() details later.

Format (max 500 words):
COMPLETED: Sub-tasks across all branches with [step_id] citations.
FINDINGS: Key discoveries — entities, dates, values with [step_id] citations.
CURRENT_STATE: Current hypothesis / candidate answer.
PENDING: Open questions / remaining verification.
\end{PromptBlock}

\noindent\textbf{BrowseComp-Plus main-summary prompt.}
\begin{PromptBlock}
Update the research summary to incorporate the masked turns being absorbed. Each turn includes the agent's reasoning and the step IDs for its actions. Then review the overall research direction: if the current approach is repeatedly failing or looping, explicitly suggest a new direction in [Pending].

Current summary:
{current_summary}

Masked turns being absorbed (reasoning + step IDs):
{steps_text}

Format:
[What was done] Key actions with item IDs like [s1]
[Key findings] Specific discoveries with docids
[Pending] Remaining questions and next steps, with attempt count for each. If the current direction has failed repeatedly, suggest a concrete alternative angle to try instead.

Summarize within each three section above whenever possible without losing references.

Write the updated summary:
\end{PromptBlock}

\end{document}